\documentclass[runningheads]{llncs}
\usepackage[T1]{fontenc}
\usepackage{newtxtext}       %
\usepackage[varvw]{newtxmath}       
\usepackage[bb=ams]{mathalpha}
\usepackage{hyperref}
\usepackage{graphicx}
\usepackage{hyperref}
\usepackage{tikz}
\usetikzlibrary{arrows.meta,decorations.markings}
\usepackage{color}

\newcommand{\Mob}{\operatorname{\textnormal{M\"ob}}\left(\mathbb{S}^2\right)}
\newcommand{\mob}{{\mathfrak{m}\ddot{\mathfrak{o}}\mathfrak{b}}\left(\mathbb{S}^2\right)}
\newcommand{\argmin}[1]{\operatorname*{arg\,min}_{#1}}
\newcommand{\argmax}[1]{\operatorname*{arg\,max}_{#1}}
\newcommand{\sto}{{\scriptscriptstyle\rightarrow}}

\begin{document}
\title{Block-matching registration on the sphere using polym\"obius transformations}
\titlerunning{Block-matching polym\"obius registration}  
%
\author{Antoine Legouhy\inst{1} \and Katja Heuer\inst{1,2} \and Kevin Martinez-Anhom\inst{1} \and Nicolas Traut\inst{1} \and Erik Maikranz\inst{1} \and Roberto Toro\inst{1}}
\authorrunning{A. Legouhy et al.}
%
\institute{Institut Pasteur, Université Paris Cité, Unité de Neuroanatomie Appliquée et Théorique, F-75015 Paris, France \and
Sorbonne Université, Institut du Cerveau, CNRS, Inserm, APHP, Hôpital de la Pitié Salpêtrière, Paris, France}
\maketitle              
\begin{abstract}

The highly folded cortex of gyrencephalic brains is hard to register in 3D, so spherical registration is commonly used to instead align feature maps such as sulcal depth on a sphere.
Most existing methods rely on deformation models that only promote diffeomorphism through soft constraints, do not provide a direct inverse, and limit global alignment to rotations. They lack symmetric formulations, and some are slow or make energy functions hard to swap.
Our contribution is twofold. First, we introduce a new deformation model on the sphere, polym\"obius transformations, which are to M\"obius transformations what polyaffine ones are to affine ones in Euclidean space. M\"obius transformations are conformal diffeomorphisms of the sphere, and polym\"obius transformations blend their generators into a stationary velocity field whose exponential is a diffeomorphism by construction, with a simple inverse and support for log-Euclidean operations.
Second, we propose a spherical block-matching registration algorithm based on this model. Local matches are found independently on small blocks of the feature maps and used to estimate a M\"obius or a polym\"obius transformation. Our approach has a symmetric formulation and leverages differentiable programming, which makes it fast and modular.
We evaluate our method on the alignment of manual annotations after registration, on the recovery of synthetic deformations, and on the regularity of the estimated transformations. It compares favourably with state-of-the-art methods, yielding accurate correspondences without topological folding, while offering a new perspective on spherical registration.

\end{abstract}

\section{Introduction}

The cortex of a gyrencephalic brain is a highly folded sheet. On such a geometry, Euclidean proximity does not reflect intrinsic proximity. The two banks of a sulcus may lie less than a millimetre apart across the cleft, yet be centimetres apart along the sheet. Volumetric registration can wrongly couple the displacements of points that are close in Euclidean distance, such as the two banks of a sulcus, even though they may need to move independently.
To avoid this, cortical surfaces are commonly aligned through spherical registration. Each surface is first mapped to a sphere, onto which geometric features such as sulcal depth or curvature are carried. Registration then amounts to finding a deformation of the sphere onto itself that best aligns the feature maps~\cite{fischl1999}. On the sphere, distances follow the cortical sheet and no longer shortcut through the clefts.

Existing spherical registration methods differ mostly in how they parameterise and regularise the deformation. FreeSurfer~\cite{fischl1999} moves the mesh vertices directly, with penalties on metric distortion. MSM~\cite{robinson2014} estimates rotations at control points by discrete optimisation and interpolates them, and a later version~\cite{robinson2018} adds higher-order strain penalties to reduce distortion. In both cases, invertibility is encouraged by the regularisation rather than guaranteed by construction, and the inverse is not directly available.
Diffeomorphic transformations can be obtained by integrating velocity fields. Spherical Demons~\cite{yeo2010} adapts diffeomorphic demons~\cite{vercauteren2008} to the sphere, with updates given by exponentials of stationary velocity fields (SVF)~\cite{arsigny2006}, while LDDMM~\cite{glaunes2004} integrates time-varying velocity fields, at a higher computational cost.
Learning-based methods~\cite{cheng2020,zhao2021,suliman2022,ren2024} predict the deformation in a single pass. They are very fast once trained, but require representative training data, which is scarce for developing or non-human brains.
All these methods minimise an energy made of a similarity term and a regularisation term, balanced by a weight that has to be tuned. This energy is often tied to hand-derived gradients or to a dedicated optimiser, which makes it difficult to change. Moreover, these methods generally lack a symmetric formulation, restrict global alignment to a rotation, and lack a clean mechanism to sum or scale transformations.

Block matching~\cite{ourselin2000,commowick2012a,commowick2012b,modat2014} offers an alternative route to energy minimisation.
It alternates between independently matching small patches (blocks) defined in the reference image to their most similar blocks in the moving image within a local search range, and robustly fitting a smooth transformation to these matches.
Similarity and regularisation are thus decoupled, with no weight to balance between them. The matching is naturally parallel, and redoing the search at each iteration helps escape local minima. To the best of our knowledge, no block-matching algorithm has yet been developed for the sphere.

Within the SVF framework~\cite{arsigny2006}, polyaffine transformations~\cite{arsigny2009,legouhy2023} fuse a few local affine transformations into a single diffeomorphism, which makes them a compact and interpretable model. The sphere, however, has no affine transformations. Their natural counterpart is the group of M\"obius transformations, the orientation-preserving conformal diffeomorphisms of the sphere, which includes rotations as well as dilations that shrink areas around one point and grow them around its antipode. Conformal maps have been used to parameterise the cortex, onto the sphere~\cite{gu2004} or onto a model-driven planar domain~\cite{auzias2013}, and M\"obius transformations to align sulci across subjects~\cite{tosun2004}.

Our contribution is twofold. First, we introduce polym\"obius transformations, which are to M\"obius transformations what polyaffine transformations are to affine ones. Local M\"obius generators are fused into an SVF, whose integration yields a diffeomorphism of the sphere that supports log-Euclidean operations, including inversion. Second, we bring block-matching registration to the sphere and use it to estimate M\"obius or polym\"obius transformations. The scheme admits a symmetric formulation, and its implementation with differentiable programming makes it fast and the similarity easy to swap. We evaluate the method on human, macaque and ferret data, in terms of alignment of manual annotations, regularity of the transformations and recovery of synthetic deformations. The proposed block-matching polym\"obius registration is consistently among the best-performing methods compared with FreeSurfer, MSM and Spherical Demons.

\section{Methods}

\subsection{Transformation models}

Throughout the paper, a point of the unit sphere $\mathbb{S}^2\subset\mathbb{R}^3$ is expressed in Cartesian coordinates, as a vector $x\in\mathbb{R}^3$ with $\|x\|=1$.

\subsubsection{M\"obius transformations.}

M\"obius transformations are most simply defined on the extended complex plane $\hat{\mathbb{C}}=\mathbb{C}\cup\{\infty\}$ as
\begin{equation}\label{eq:mobius}
T_{\hat{\mathbb{C}}}(z)=\frac{az+b}{cz+d},\qquad a,b,c,d\in\mathbb{C},\quad ad-bc\neq0,
\end{equation}
with $T_{\hat{\mathbb{C}}}(-d/c)=\infty$ and $T_{\hat{\mathbb{C}}}(\infty)=a/c$ (both $\infty$ if $c=0$). They are the only orientation-preserving conformal (angle-preserving) diffeomorphisms of $\hat{\mathbb{C}}$. The coefficients are defined up to a common factor, which leaves six real degrees of freedom. 

The stereographic projection $\sigma$ maps the unit sphere $\mathbb{S}^2\subset\mathbb{R}^3$ onto $\hat{\mathbb{C}}$.
It carries every M\"obius transformation $T_{\hat{\mathbb{C}}}$ of the plane to a transformation $T_{\mathbb{S}^2}$ of the sphere through
$T_{\mathbb{S}^2}=\sigma^{-1}\circ T_{\hat{\mathbb{C}}}\circ\sigma .$
Since $\sigma$ is conformal, M\"obius transformations are also the only orientation-preserving conformal diffeomorphisms of the sphere. 

\begin{figure}[!h]
\centering
\includegraphics[width=\linewidth]{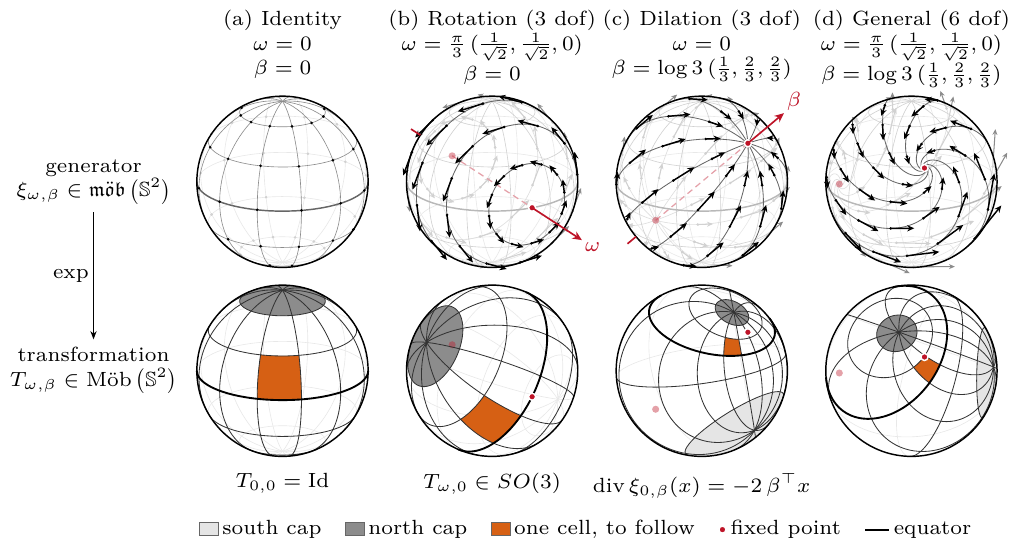}
\caption{M\"obius generators and associated transformations for (a)~the identity, (b)~a rotation, (c)~a dilation and (d)~a general M\"obius transformation.}
\label{fig:mobius_gen}
\end{figure}

The M\"obius transformations of the sphere form a Lie group $\Mob$, whose Lie algebra $\mob$ is the space of generators $\xi_{\omega,\beta}$, the tangent vector fields defined by
\begin{equation}\label{eq:xi}
\xi_{\omega,\beta}(x)=\omega\times x+\beta-(\beta^\top x)\,x,\qquad \omega,\beta\in\mathbb{R}^3,
\end{equation}
with rotation vector $\omega$ and dilation vector $\beta$. The generators are linear in $(\omega,\beta)$: $\alpha\,\xi_{\omega,\beta}+\alpha'\,\xi_{\omega',\beta'}=\xi_{\alpha\omega+\alpha'\omega',\,\alpha\beta+\alpha'\beta'}$ for $\alpha,\alpha'\in\mathbb{R}$.
The flow $T^t$ of $\xi_{\omega,\beta}$, defined by $\frac{d}{dt}T^t(x)=\xi_{\omega,\beta}\big(T^t(x)\big)$ with $T^0=\mathrm{Id}$, is a one-parameter subgroup of $\Mob$. Hence the exponential $\exp(\xi_{\omega,\beta})=T^1$ of any generator is a M\"obius transformation and, conversely, every M\"obius transformation can be written in this form.
The rotation generator $\xi_{\omega,0}$ yields the rotation by the angle $\|\omega\|$ about $\omega/\|\omega\|$, and the dilation generator $\xi_{0,\beta}$ yields the dilation with rate $\|\beta\|$ towards $\beta/\|\beta\|$. Only $\beta$ changes area and $\operatorname{div}\xi_{\omega,\beta}(x)=-2\,\beta^\top x$, with areas shrinking around $\beta/\|\beta\|$ and growing around its antipode. If both $\omega$ and $\beta$ are zero, the resulting transformation is the identity. Figure~\ref{fig:mobius_gen} shows various M\"obius generators and their resulting transformations.

Relative to a point $x_i\in\mathbb{S}^2$, a rotation vector splits as $\omega=\theta\,x_i+x_i\times\tau$, with $\theta=\omega^\top x_i$ and $\tau=\omega\times x_i=\xi_{\omega,0}(x_i)$ tangent at $x_i$. We call the first term the \emph{spin}, which turns the neighbourhood of $x_i$ about $x_i$, and the second the \emph{translation}, a rotation about an axis orthogonal to $x_i$ that moves $x_i$ along a great circle by the angle $\|\tau\|$. These terms describe how $x_i$ and its surroundings move on the sphere, but both are rotations in~$\mathbb{R}^3$.

Through the isomorphism between $\Mob$ and the Lorentz group $SO^+(3,1)$~\cite{penrose1984}, the exponential of a M\"obius generator can be computed with a simple matrix exponential:
\begin{equation}\label{eq:lorentz}
\exp\begin{pmatrix}[\omega]_\times & \beta\\ \beta^\top & 0\end{pmatrix}=\begin{pmatrix}L & p\\ q^\top & r\end{pmatrix},\qquad
T(x)=\frac{L\,x+p}{q^\top x+r},
\end{equation}
where $[\omega]_\times\in\mathbb{R}^{3\times3}$ is the cross-product matrix such that $[\omega]_\times x=\omega\times x$, with $L\in\mathbb{R}^{3\times3}$, $p,q\in\mathbb{R}^3$ and $r\in\mathbb{R}$. The inverse can easily be obtained as $T^{-1}(x)=(L^\top x-q)/(r-p^\top x)$.

\subsubsection{Polym\"obius transformations.}
\label{sec:polymobius}
M\"obius transformations are global, parameterised by only six parameters for the whole sphere. To obtain a more local and expressive transformation model, we define polym\"obius transformations by analogy with polyaffine ones~\cite{arsigny2009,legouhy2023}, fusing several local M\"obius transformations into an overall diffeomorphism.

\begin{figure}[!h]
\centering
\includegraphics[width=\linewidth]{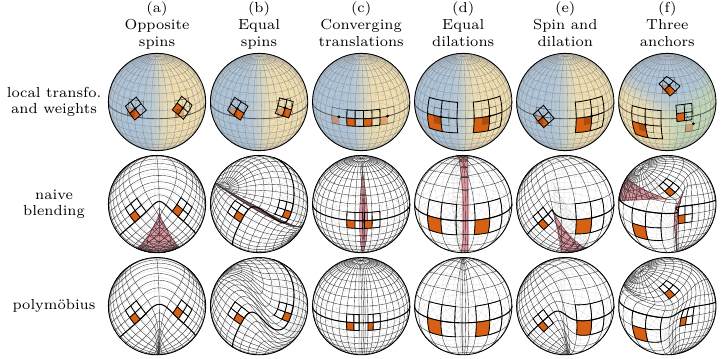}
\caption{Fusion of local M\"obius transformations. Top: the $T_i$, with their anchors $x_i$ (dots) and weights $w_i$ (colours). Middle: naive average $\sum_i w_i(x)\,T_i(x)$, projected onto the sphere, which folds (pink). Bottom: polym\"obius transformation $\varphi$, which does not fold (diffeomorphic).
(a)~Spins of $\pm45^\circ$. (b)~Two spins of $65^\circ$. (c)~Two converging translations of $20^\circ$. (d)~Two dilations of rate $\log 2$ away from the anchors. (e)~A spin of $45^\circ$ and a dilation of rate $\log 2$ away from the anchors. (f)~A spin of $45^\circ$, a dilation of rate $\log 2$ and a translation of $20^\circ$.
The weights are Gaussians ($\sigma=0.32$~rad) of the geodesic distance to the anchors.}
\label{fig:polymobius}
\end{figure}

Let $\{T_i=\exp(\xi_i)\}_i$ be M\"obius transformations, each associated with a generator $\xi_i=\xi_{\omega_i,\beta_i}\in\mob$ and attached to an anchor point $x_i\in\mathbb{S}^2$. Let $w_i$ be $C^1$ weight functions on the sphere, with $\sum_i w_i(x)=1$ for all $x$, that modulate the influence of each $T_i$ according to the distance to its anchor.
The average of the transformed points $T_i(x)$ would not lie on the sphere and, even once projected back, would not in general be invertible (Fig.~\ref{fig:polymobius}, middle). Instead, we average the generators pointwise, as tangent vectors at $x$, into a stationary velocity field $v$. This is the infinitesimal counterpart of the naive average, and the polym\"obius transformation is defined as its exponential:
\begin{equation}\label{eq:polymobius}
v(x)=\sum_{i} w_i(x)\,\xi_i(x),\qquad
\varphi=\exp(v),
\end{equation}
where $\varphi=\varphi^1$ is the flow of $v$ at time one, $\frac{d}{dt}\varphi^t(x)=v\big(\varphi^t(x)\big)$ with $\varphi^0=\mathrm{Id}$. Polym\"obius transformations thus fall within the stationary velocity field framework~\cite{arsigny2006,vercauteren2008}, which has already been exploited on $\mathbb{S}^2$ in~\cite{yeo2010}.
Unlike for a single M\"obius transformation, $\varphi$ has to be computed by numerical integration, such as Runge--Kutta or scaling-and-squaring~\cite{arsigny2009,arsigny2006}. 
Since the generators $\xi_i$ are $C^\infty$ and the weights are $C^1$, $v$ is a $C^1$ tangent vector field. On the compact sphere, the flow of such a vector field is defined for all times and is a diffeomorphism at each time~\cite{glaunes2004}. Hence, $\varphi$ is a diffeomorphism by construction~(Fig.~\ref{fig:polymobius}, bottom).

This representation supports log-Euclidean operations~\cite{arsigny2006}. Since the flow is a one-parameter group, $\varphi^s\circ\varphi^t=\varphi^{s+t}$, any power of $\varphi$ is obtained by scaling $v$, as $\varphi^\alpha=\exp(\alpha v)$. The inverse is simply $\varphi^{-1}=\exp(-v)$ and the square root $\varphi^{1/2}=\exp(v/2)$. Likewise, the log-Euclidean mean of $\{\varphi_k=\exp(v_k)\}_{k=1}^n$ is the diffeomorphism $\exp\big(\tfrac{1}{n}\sum_k v_k\big)$, which is key for template creation~\cite{bossa2007,legouhy2019}.

The fusion is also independent of the frame. Since $\xi_{Q\omega,Q\beta}(Qx)=Q\,\xi_{\omega,\beta}(x)$ for any $Q\in SO(3)$, rotating anchors and generators by $Q$ yields $Q\circ\varphi\circ Q^{-1}$, provided the weights depend only on the distance to the anchors. Finally, $\operatorname{div}v=\sum_i w_i\operatorname{div}\xi_i+\sum_i\nabla w_i\cdot\xi_i$, and since $\sum_i\nabla w_i=0$, area can change not only through the dilations $\beta_i$ but also wherever neighbouring generators differ, even when every $T_i$ is a rotation.

\subsection{Block-matching M\"obius and polym\"obius registration}

Let $\mathcal{S}_R$ and $\mathcal{S}_M$ be the reference and moving surfaces to be aligned. Through a spherical parameterisation of each surface, a feature such as sulcal depth is represented by the maps $R,M:\mathbb{S}^2\to\mathbb{R}$, respectively. We seek a diffeomorphism $\varphi:\mathbb{S}^2\to\mathbb{S}^2$, in our case a M\"obius or a  polym\"obius transformation (or a composition of the two), such that the moved feature map $M\circ\varphi$ is aligned with $R$. 

Block matching is an established registration strategy for Euclidean images (in $\mathbb{R}^n$)~\cite{ourselin2000,commowick2012a,commowick2012b,modat2014}, which we adapt here to the sphere. 
In block-matching registration, small patches (blocks) are first defined on the reference map $R$, and the registration iterates over three steps. In the matching step, the most similar block in the moved map $M\circ\varphi$ is sought independently for each reference block. In the estimation step, a transformation increment is estimated from the matches between homologous blocks. Finally, in the update step, $\varphi$ is updated with this increment. The whole process is repeated from coarse to fine, with blocks that are increasingly small and dense.

\subsubsection{Block matching.}
A block is a small part of a feature map. On an icosphere, its support is the set $P_i=\{x_{ip}\}_p$ of vertices in the $k$-ring neighbourhood of a centre vertex $x_i$, including $x_i$ itself. The corresponding block of $R$, for instance, is $R(P_i)$. The block centres are distributed roughly uniformly over the sphere and blocks can overlap.

Block matching then amounts to many mini intensity-based registrations solved independently and in parallel. For each reference block $R(P_i)$, we seek the rotation $T_i=\exp(\xi_i)$ that maps $P_i$ to the support of the homologous block in $M\circ\varphi$, by maximising the similarity between the two blocks over the rotation generators $\xi_{\omega,0}$:
\begin{equation}\label{eq:block-matching}
\omega_i=\argmax{\omega\in\mathbb{R}^3}\; \operatorname{Sim}\big(R(P_i),\,(M\circ\varphi\circ\exp(\xi_{\omega,0}))(P_i)\big),\qquad \xi_i=\xi_{\omega_i,0}
\end{equation}
Any similarity measure can be used, but the correlation coefficient (or its square) is well suited to such small supports.
Each block thus has three degrees of freedom: two for the translation of its centre $x_i$ and one for its spin about $x_i$.
Dilations are poorly determined at this scale and are left out, much as blocks only undergo rigid transformations with Euclidean images~\cite{ourselin2000,commowick2012a,commowick2012b}.
Each match is a local correspondence between the reference and moving maps, characterised by a block centre $x_i$, a rotation generator $\xi_i=\xi_{\omega_i,0}$ and a confidence $\lambda_i$, based on the similarity of the matched blocks and the variance of $R(P_i)$, so that poorly matched or uninformative blocks contribute less.

\subsubsection{M\"obius estimation.}\label{sec:mobius-estimation}
One can estimate a single M\"obius transformation $\widehat{T}=\exp(\widehat{\xi})$ that best fits all the local matches $\{(x_i,\xi_i,\lambda_i)\}_i$. Since each $\xi_i$ only describes the motion around $x_i$, and only as a rotation, a candidate generator $\xi_{\omega,\beta}$ cannot be compared with it directly. 
At $x_i$, however, $\xi_{\omega,\beta}$ gives the block the same translation and spin as the rotation generator $\xi_{\omega+x_i\times\beta,\,0}$, so we compare $\xi_i=\xi_{\omega_i,0}$ with this local equivalent:
\begin{equation}\label{eq:generator-fit}
(\widehat{\omega},\widehat{\beta})=\argmin{\omega,\beta\in\mathbb{R}^3}\;\sum_i\lambda_i\,\big\|\omega+x_i\times \beta-\omega_i\big\|^2,\qquad
\widehat{\xi}=\xi_{\widehat{\omega},\widehat{\beta}}.
\end{equation}
This is a linear least-squares problem. Although each block is only rotated, the estimated transformation is not restricted to a rotation.
The rotation accounts for the motion shared by all the blocks, and the dilation for how their translations converge or diverge across the sphere.
For instance, blocks moving apart around a point $n$ give $\widehat{\beta}$ pointing towards $-n$, so areas expand around $n$ and shrink around $-n$.
When only a rotation is sought ($\beta=0$), $\widehat{\xi}$ reduces to the weighted average of the $\xi_i$. To improve robustness, the estimation can be repeated in an iteratively reweighted least-squares fashion, in which the confidences of matches with large residuals are reduced by Welsch weights~\cite{commowick2012a}.

\subsubsection{Polym\"obius estimation.}\label{sec:polymobius-estimation}
A single M\"obius transformation cannot capture the local differences between two surfaces. The matches $\{(x_i,\xi_i,\lambda_i)\}_i$ can instead be combined locally around each block centre and fused into a polym\"obius transformation (Section~\ref{sec:polymobius}).

\paragraph{Local M\"obius generators.}
We consider two variants to obtain local generators characterising the polym\"obius transformation, either directly~(A) or from neighbourhoods~(B):

\begin{itemize}
\item[A.] The matches are used as they are, $\tilde{\xi}_i=\xi_i$ and $\tilde{\lambda}_i=\lambda_i$. Although each $\tilde{\xi}_i$ is a rotation generator, differences between neighbouring rotations still allow the polym\"obius fusion to locally shrink or expand areas.
\item[B.] A single block is too small to determine a dilation reliably, but neighbouring blocks together can. As for local affine transformations in~\cite{legouhy2023}, we therefore fit a M\"obius transformation around each $x_i$ to the matched points of its neighbouring blocks, with its dilation axis constrained to $x_i$:
\begin{equation}\label{eq:local-fit}
(\tilde{\omega}_i,\tilde{\kappa}_i)=\argmin{\omega\in\mathbb{R}^3,\,\kappa\in\mathbb{R}}\;\sum_{j\in\mathcal{N}_i}\lambda_j\sum_{x\in P_j} d\big(\exp(\xi_{\omega,\kappa x_i})(x),\,T_j(x)\big)^2, \quad\ \ \tilde{\xi}_i=\xi_{\tilde{\omega}_i,\tilde{\kappa}_i x_i},
\end{equation}
where $\mathcal{N}_i$ are the neighbouring blocks of $x_i$ (including $x_i$) and $d$ is the geodesic distance. Area changes are thus estimated explicitly by $\tilde{\kappa}_i$, rather than arising only from the fusion. The confidence $\tilde{\lambda}_i$ is derived from the $\lambda_j$ and from how well the fitted transformation agrees with the matched points.
\end{itemize}

\paragraph{Fusion.}
The local generators first undergo a fluid-like regularisation, as in~\cite{vercauteren2008,commowick2012a}, by an average weighted by distance and confidence:
\begin{equation}\label{eq:average}
\bar{\xi}_i=\frac{\sum_j\tilde{\lambda}_j\,K_f(x_i,x_j)\,\tilde{\xi}_j}{\varepsilon_f+\sum_j\tilde{\lambda}_j\,K_f(x_i,x_j)},
\end{equation}
where $K_f$ is a Gaussian kernel of the geodesic distance. In variant~A, this average is what pools neighbouring matches, whereas in variant~B the neighbourhood fit already does so, and a narrower $K_f$ only smooths the result further. This average can be made robust by iterative reweighting with Welsch weights (Section~\ref{sec:mobius-estimation}, \cite{commowick2012a}).
At each level, the deformation is represented only by generators at the block centres, and its velocity field is their polym\"obius fusion (Section~\ref{sec:polymobius}). The increment is thus:
\begin{equation}\label{eq:fusion}
\delta v(x)=\sum_i w_i(x)\,\bar{\xi}_i(x),\qquad w_i(x)=\frac{K_v(x,x_i)}{\varepsilon_v+\sum_j K_v(x,x_j)},
\end{equation}
where $K_v$ is a kernel of the same form as $K_f$ with its own width. The background weights $\varepsilon_f,\varepsilon_v>0$ act as those of an identity transformation spread uniformly over the sphere, which prevails where matches are scarce or unreliable. The field is never stored on a grid: it is evaluated exactly wherever needed, and the increment $\delta\varphi=\exp(\delta v)$ is a polym\"obius transformation.

\subsubsection{Update.}\label{sec:update}
Composing the current transformation $\varphi=\exp(v)$ with the increment, $\varphi\circ\exp(\delta v)$, gives a diffeomorphism, but in general not the exponential of a single stationary velocity field. We therefore approximate it by such an exponential, whose velocity field is given by the first-order terms of the Baker--Campbell--Hausdorff (BCH) formula:
\begin{equation}\label{eq:update}
\exp(v)\circ\exp(\delta v)\approx\exp(v+\delta v).
\end{equation}
This approximation is sufficient as long as $\delta v$ remains small~\cite{vercauteren2008,commowick2012a}. It represents the transformation by a single velocity field rather than a growing chain of compositions, so that the log-Euclidean properties of Section~\ref{sec:polymobius} are preserved.

Let $v=\sum_i w_i\,\eta_i$ be the current field. Since $v$ and $\delta v$ are built with the same weights, the update simply adds their generators, and the sums undergo an elastic-like regularisation, as in~\cite{vercauteren2008,commowick2012a}. This yields the generators $\eta'_i$ of the updated field $v'$:
\begin{equation}\label{eq:elastic}
\eta'_i=\frac{\sum_j K_e(x_i,x_j)\,(\eta_j+\bar{\xi}_j)}{\sum_j K_e(x_i,x_j)},
\end{equation}
where $K_e$ is another kernel similar to $K_v$ and $K_f$. Unlike the fluid-like average of Eq.~\eqref{eq:average}, which only smooths each update, this average smooths the accumulated deformation, so that irregularities cannot add up over the iterations.

In practice, $\exp(v)$ is computed by Runge--Kutta integration of each point's trajectory, with $v$ defined everywhere and each step projected back onto the sphere. Since the icosphere defines a fixed grid, scaling-and-squaring~\cite{arsigny2009,arsigny2006} is also possible. It is faster but less accurate, as each squaring requires an interpolation on the grid.

\subsubsection{Overall algorithm.}
\paragraph{Coarse to fine.} Typically, a M\"obius registration is followed by a polym\"obius one. Each proceeds from coarse to fine icosphere resolution. The blocks become more numerous and cover a smaller area, while the smoothing of the maps, the search range and the kernel widths decrease. The generators of the previous scale are used to evaluate the velocity field at the new scale, where it serves as initialisation.

\paragraph{Symmetric version.} The above scheme is asymmetric, since only $M$ is deformed. In an alternative symmetric formulation (kissing in the sense of~\cite{commowick2019}), both maps are deformed halfway towards each other. With $\varphi=\exp(v)$, we seek $v$ such that $R_{1/2}=R\circ\exp(-v/2)$ and $M_{1/2}=M\circ\exp(v/2)$ match. Blocks of $R_{1/2}$ are matched in $M_{1/2}$, giving $\delta v_{R_{1/2}\sto M_{1/2}}$, and conversely. Since they point in opposite directions, they are combined as
\begin{equation}\label{eq:symmetric-increment}
\delta v=\big(\delta v_{R_{1/2}\sto M_{1/2}}-\delta v_{M_{1/2}\sto R_{1/2}}\big)/2.
\end{equation}
Each half transformation is then composed with $\exp(\delta v/2)$, which gives
\begin{equation}\label{eq:symmetric-update}
\exp(v/2)\circ\exp(\delta v)\circ\exp(v/2)\approx\exp(v+\delta v).
\end{equation}
The second-order term of the BCH formula cancels, so this approximation is more accurate than Eq.~\eqref{eq:update}. Swapping $R$ and $M$ only changes the sign of every increment, so the registration of $R$ to $M$ is $\exp(-v)$.

\paragraph{Triangle flips.} Although $\exp(v)$ is a diffeomorphism, the triangles of a surface mesh can still flip when only their vertices are mapped. The change in $v$ is therefore reduced around newly flipped or nearly flipped triangles until none remain.


\section{Evaluation}

\subsection{Data}

We use four datasets that mix adult and developing brains, human and non-human species, white and mid-cortical surfaces, and single hemispheres and whole brains.

\begin{itemize}
    \item \emph{Human.} Mindboggle-101~\cite{klein2012} provides the FreeSurfer surfaces and spheres of 101 healthy adults, with 31 manually labelled cortical regions (Desikan-Killiany-Tourville protocol). We use the white surfaces of 60 held-out subjects, each registered once as source and once as target in both hemispheres (120 registrations).

    \item \emph{Macaque.} From the fetal rhesus macaque atlas of~\cite{karpf2025}, we use the left-hemisphere mid-cortical templates at seven gestational ages (85 to 155 days) and in the young adult. An expert neuroanatomist (\textit{anonymised}) traced the sulcal fundi at each age, from 4 to 25 sulci.

    \item \emph{Ferret.} From the FIIND dataset~\cite{toro2017}, we use one whole-brain surface at each of 6 ages, from P0 to adult, each mapped to a single sphere. An expert neuroanatomist (\textit{anonymised}) traced 17 lines: 6 sulci per hemisphere and 5 non-cortical lines, the only ones present at P0 and P4. For both species, brains at most two ages apart are registered in both directions (26 macaque and 18 ferret registrations).

    \item \emph{Synthetic.} For each human hemisphere, we generate a velocity field $v$ as the gradient plus the curl of two random spherical-harmonic expansions (degree $\le 36$), plus a rotation of at most $10^\circ$. The sphere deformed by $\exp(-v/2)$ and $\exp(v/2)$ gives the moving and reference spheres, related by the known transformation $\exp(v)$ (median non-rigid displacement $4.2^\circ$).
\end{itemize}

\subsection{Competing methods}\label{sec:competitors}

We compare our method with established ones, all starting from the same spheres and matching sulcal depth. We roughly tuned them to the same smoothness, taking aMSM as the reference. Spherical Demons and FreeSurfer, in particular, were too stiff by default.
\begin{itemize}
    \item \emph{Polym\"obius.} Symmetric versions of variants A and B are run, with a global M\"obius level followed by three polym\"obius levels. $K_f$ has a width of 1.5 block spacings for A and 0.6 for B. $K_e$ has widths of 0.85, 2.1 and 2.1 over the levels, and $K_v$ a width of 0.6. We set $\varepsilon_f=0.22$ and $\varepsilon_v=0.1$.
They are initialised by an exhaustive rotation search with a 12$^\circ$ step.
The global M\"obius level alone is also reported.
    \item \emph{MSM and aMSM.} MSM~\cite{robinson2014} optimises control-point rotations discretely, with a smoothness penalty. aMSM~\cite{robinson2018} replaces this penalty by a strain energy on the anatomical surfaces. We used FSL's \texttt{msm} (standard pairwise configuration) and MSM~v3 (longitudinal configuration), both after MSM's rotation stage.
    \item \emph{Spherical Demons}~\cite{yeo2010} composes exponentials of smooth velocity fields. It is regularised by Gaussian smoothing of the updates and of the displacement. We ran a Python port of v1.5.1 in pairwise mode, with an atlas variance of 0.5.
    \item \emph{FreeSurfer}~\cite{fischl1999} moves the vertices by gradient descent. It is regularised by penalties on metric distortion and folding. We ran \texttt{mris\_register} (v8.2.0) subject to subject, with \texttt{-1 -nocurv -dist 1}. For macaque and ferret, distortion is measured on the given sphere (\texttt{-O sphere -dist 0.1}), and coarse meshes are subdivided.
\end{itemize}

\subsection{Metrics}\label{sec:metrics}

The evaluation covers the alignment of annotations, the regularity of the transformations, the recovery of known transformations and the processing time.
\begin{itemize}
\item \emph{Alignment.} We compare the manual annotations of the moved and reference subjects. On the human data, we measure the overlap of the labels by their Dice score, averaged over labels and weighted by vertex area on the white surface. On the macaque and ferret data, we measure the mean geodesic distance between corresponding points of the sulcal lines, resampled evenly in arc length, on the moving cortical surface.

\item \emph{Regularity.} We measure the regularity of the transformation through its Jacobian determinant $\det J$ on the reference sphere. The strength of local expansions and contractions is given by $|\log\det J|$, how abruptly they vary by $\|\nabla\log\det J\|$ (per mm). The number of folds is also counted, indicating where topology is not preserved.

\item \emph{Transformation recovery.} On the human data, a synthetic ground-truth transformation is known at each reference vertex. We compare it with the estimated one through the distance between the true and estimated positions of each vertex on the moving white surface, averaged over vertices.

\item \emph{Processing time.} We report the wall-clock time per registration on 8 cores of an AMD EPYC 9655P, including initial alignment.
\end{itemize}

\subsection{Results}

\begin{figure}[!ht]
\centering
\includegraphics[width=\linewidth]{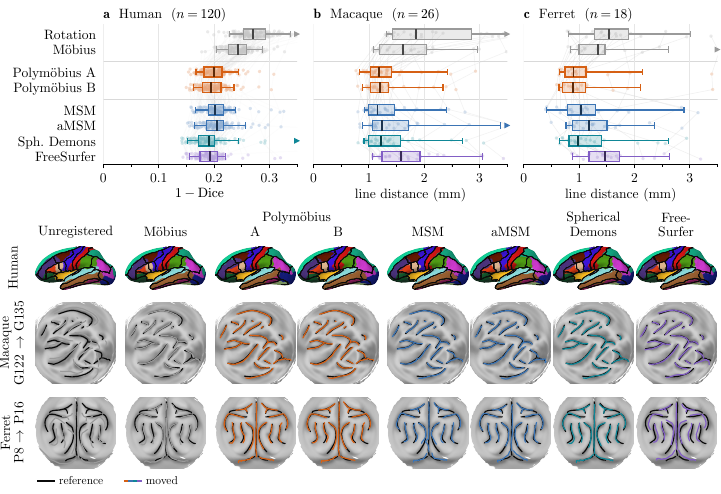}
\caption{Alignment of manual annotations; lower is better. (a--c)~$1-\mathrm{Dice}$ of the 31 DKT labels on Mindboggle-101 (a, $n=120$), and distance between mapped and target sulcal lines for macaque (b, $n=26$) and ferret (c, $n=18$) pairs at most two ages apart; ferret pairs with P0 or P4 use the 5 non-cortical lines only. Bottom: one hand-picked example per dataset. Human: moving labels carried to the reference, reference borders in black. Macaque and ferret: target lines (black) and mapped lines (colour) on a flat map of the target.}
\label{fig:alignment}
\end{figure}

Label overlap on human brains is similar for all deformable methods (median Dice 0.80--0.81; Fig.~\ref{fig:alignment}a). On developing brains, polym\"obius gives the lowest sulcal-line distance in the ferret (0.90 vs.\ 0.97--1.18\,mm) and is on par in the macaque (1.18--1.20 vs.\ 1.16--1.24\,mm; Fig.~\ref{fig:alignment}.b,c).

\begin{figure}[!ht]
\centering
\includegraphics[width=\linewidth]{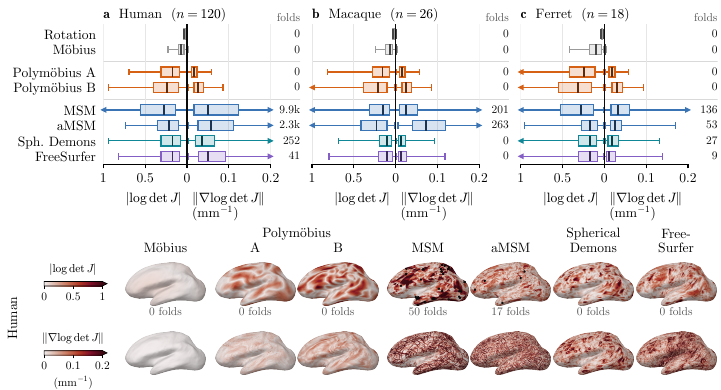}
\caption{Regularity of the sphere maps; lower is better. (a--c)~Area-weighted distributions of $|\log\det J|$ and $\|\nabla\log\det J\|$ (sphere of radius 100\,mm), pooled over all registrations (a, $n=120$; b, $n=26$; c, $n=18$); right: total number of folded regions. Bottom: the human example of Fig.~\ref{fig:alignment}, $|\log\det J|$ with folds in black (first row) and $\|\nabla\log\det J\|$ (second row).}
\label{fig:regularity}
\end{figure}

This accuracy comes with smoother maps (Fig.~\ref{fig:regularity}). Polym\"obius is the only deformable method without folds on all three datasets. Although all methods were tuned to a similar smoothness, polym\"obius has the lowest 99th percentile of $\|\nabla\log\det J\|$ on all three datasets: its area changes vary smoothly, without abrupt transitions.

\begin{figure}[!ht]
\centering
\includegraphics[width=\linewidth]{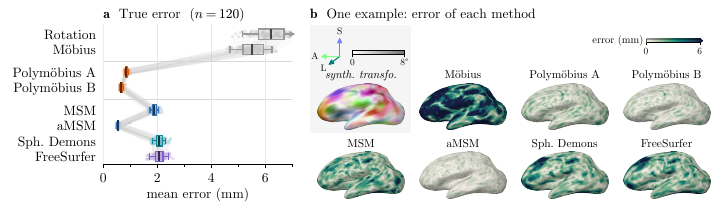}
\caption{Recovery of a known transformation on synthetic warps; lower is better. (a)~Mean distance between estimated and true correspondences on the white surface of the human test hemispheres ($n=120$). (b)~One example: displacement of the true transformation and error maps.}
\label{fig:synthetic}
\end{figure}

On synthetic warps, generated as flows of smooth velocity fields, a model close to that of polym\"obius and of Spherical Demons, polym\"obius B recovers the true map to 0.66\,mm, second only to aMSM (0.53\,mm, with 866 folds) and well ahead of MSM, Spherical Demons and FreeSurfer (1.9--2.1\,mm; Fig.~\ref{fig:synthetic}).

A symmetric polym\"obius registration, which gives both directions, takes 89 to 127\,s on human brains, similar to Spherical Demons (103\,s) and FreeSurfer (91\,s), and 3 to 50 times faster than MSM (434\,s) and aMSM (4604\,s).


\section{Discussion and conclusion}

Spherical registration has mostly relied on penalties to discourage folding. Polym\"obius transformations are diffeomorphic by construction, and our results show that this guarantee need not come at the expense of alignment: no fold occurred in any experiment, and area changes vary smoothly. Spherical Demons, also based on stationary velocity fields, still folds sometimes, suggesting that the guarantee depends as much on how the flow is computed on the mesh as on the framework.

Our two contributions are independent but synergise well. Polym\"obius transformations could be estimated by other means, and spherical block matching could fit other models. Each block match is given by a rotation generator, itself a M\"obius generator, which the model can fuse directly. The model is also flexible in that generators can be restricted, for instance to rotations only and/or to dilations along a fixed axis. Variants A and B differ in how area changes arise. In variant A, the local generators are rotations, as in a polyrigid model, and area changes emerge implicitly from the fusion, where neighbouring rotations differ. In variant B, a dilation about each anchor is estimated explicitly from neighbouring matches.

Our evaluation has limitations. The synthetic warps are flows of smooth velocity fields, which favours polym\"obius and Spherical Demons. Even so, aMSM recovers them more accurately, though with folds. On real data, Dice barely separates the methods and polym\"obius is only on par in the macaque. Moreover, the competing methods were only roughly matched in smoothness, and only sulcal depth was used. Finally, our method measures distances on the sphere, so the regularisation is uneven where the parameterisation distorts areas. Block sizes and kernel widths could follow the metric induced by the spherical mapping without affecting the diffeomorphism guarantee.

The framework opens several perspectives, such as other constraints on the generators or other features, including multimodal ones. Since the model is differentiable, it could also serve as a transformation layer in deep learning. Being defined by a stationary velocity field, it supports template creation through log-Euclidean averages~\cite{bossa2007,schuh2015,legouhy2019}. Performing consistently well across species and ages, it also suits cross-species comparative studies~\cite{heuer2025,eichert2020} and studies of brain development, including gyrification~\cite{bozek2018,garcia2018}.

In conclusion, we introduced polym\"obius transformations and a block-matching scheme to estimate them on the sphere. They form a principled, diffeomorphic and modular framework for spherical registration, consistently among the best-performing methods across species and developmental stages. The code is available at \url{https://github.com/alegouhy/polymobius}.

\begin{credits}
\subsubsection{\ackname} 
This work is supported by the ERC grant UNFOLD (ERC-2023-SyG n°101118729). Funded by the European Union. Views and opinions expressed are however those of the author(s) only and do not necessarily reflect those of the European Union or the European Research Council Executive Agency. Neither the European Union nor the granting authority can be held responsible for them.

\subsubsection{\discintname}
The authors have no competing interests to declare.

\end{credits}
%
%
%
\bibliographystyle{splncs04}
\bibliography{refs}
\end{document}